\documentclass[manuscript=article]{achemso}
\makeatletter
\renewcommand*{\acs@author@fnsymbol@symbol}[1]{%
  \ifcase #1 *\else \mathrm{\the\numexpr#1\relax}\fi
}
\makeatother
\usepackage[T1]{fontenc}
\usepackage{lmodern}
\usepackage{amsmath}
\usepackage{xcolor}
\usepackage[breaklinks=true,hidelinks]{hyperref}
\SectionNumbersOn
\AtBeginDocument{\singlespacing}
\author{Xujian Wang\textsuperscript{\#}}
\affiliation[University of Pittsburgh]
{Department of Pharmaceutical Sciences and Computational Chemical Genomics Screening Center, School of Pharmacy, University of Pittsburgh, Pittsburgh, Pennsylvania 15261, United States}
\alsoaffiliation{Department of Computational and Systems Biology, School of Medicine, University of Pittsburgh, Pittsburgh, Pennsylvania 15261, United States}
\alsoaffiliation{Ray and Stephanie Lane Computational Biology Department, School of Computer Science, Carnegie Mellon University, Pittsburgh, Pennsylvania 15213, United States}

\author{Yuyang Wu\textsuperscript{\#}}
\affiliation{Ray and Stephanie Lane Computational Biology Department, School of Computer Science, Carnegie Mellon University, Pittsburgh, Pennsylvania 15213, United States}
\alsoaffiliation{Department of Chemistry, Carnegie Mellon University, Pittsburgh, Pennsylvania 15213, United States}

\author{Zexuan Wei\textsuperscript{\#}}
\affiliation{Department of Chemistry, Brandeis University, Waltham, Massachusetts 02453, United States}

\author{Xingqun Gao\textsuperscript{\#}}
\affiliation{Department of Civil and Environmental Engineering, Swanson School of Engineering, University of Pittsburgh, Pittsburgh, Pennsylvania 15261, United States}

\author{Ilkwon Cho}
\affiliation{Department of Chemistry, Carnegie Mellon University, Pittsburgh, Pennsylvania 15213, United States}

\author{Runtian Gao}
\affiliation{Department of Chemistry, Carnegie Mellon University, Pittsburgh, Pennsylvania 15213, United States}

\author{Taoyu Niu}
\affiliation[University of Pittsburgh]
{Department of Pharmaceutical Sciences and Computational Chemical Genomics Screening Center, School of Pharmacy, University of Pittsburgh, Pittsburgh, Pennsylvania 15261, United States}

\author{Lei Fang}
\email{lei.fang@pitt.edu}
\affiliation{Department of Civil and Environmental Engineering, Swanson School of Engineering, University of Pittsburgh, Pittsburgh, Pennsylvania 15261, United States}

\author{Yihan Shao}
\email{yihanshao@brandeis.edu}
\affiliation{Department of Chemistry, Brandeis University, Waltham, Massachusetts 02453, United States}

\author{Olexandr Isayev}
\email{olexandr@olexandrisayev.com}
\affiliation{Ray and Stephanie Lane Computational Biology Department, School of Computer Science, Carnegie Mellon University, Pittsburgh, Pennsylvania 15213, United States}
\alsoaffiliation{Department of Chemistry, Carnegie Mellon University, Pittsburgh, Pennsylvania 15213, United States}

\author{Junmei Wang}
\email{juw79@pitt.edu}
\affiliation[University of Pittsburgh]
{Department of Pharmaceutical Sciences and Computational Chemical Genomics Screening Center, School of Pharmacy, University of Pittsburgh, Pittsburgh, Pennsylvania 15261, United States}

\title[Multi-agent co-design of scientific software]
  {Multi-agent co-design of numerical algorithms and scientific software}

\hypersetup{breaklinks=true}

\begin{document}

\begin{abstract}
The range of phenomena accessible to numerical simulation
depends on the methods available in scientific software
and the scales at which they can be applied. We developed
ATLAS, a multi-agent framework that uses large language
models to co-design numerical algorithms and software
around scientific objectives, with independent verification
of numerical and physical properties. Across 51 scientific
computing tasks, ATLAS completed 82\%, against
49--75\% for nine standalone coding agents. Combining new
functionality with greater computational efficiency revealed
the role of solvent reorganization in fluorescence quenching,
the contribution of reversible carbon--carbon bond formation
to enzymatic regioselectivity, and the amplification of
background motion by rotation, which masks extreme vertical
drafts in stratified turbulence and invalidates vertical-velocity
kurtosis as a diagnostic for them. None of these findings required new theory. Each required an
implementation that did not exist and that no community would have
built for a single study. Designing, verifying and optimizing
software for a single scientific objective therefore changes which
questions are open to simulation.
\end{abstract}
\section{Introduction}
Advances in computational science have repeatedly expanded the range
of phenomena accessible to scientific investigation. What numerical simulation can address depends on both the methods available in scientific software and the computational scales at which those methods can be applied. Combining previously separate
methods \cite{car1985unified} or extending simulations to larger
systems and longer timescales
\cite{springel2005simulations,shaw2010atomic} can reveal physical
mechanisms that would otherwise remain inaccessible. Yet even when the underlying
theories and numerical methods are well established, the cost of
implementing and applying them efficiently can place scientific
investigations beyond practical reach \cite{prabhu2011survey}.

Recent advances in large language models (LLMs) have demonstrated
their ability to generate scientific code \cite{tian2024scicode},
optimize numerical algorithms and computational kernels
\cite{novikov2025alphaevolve,dong2026stark}, and modify established
simulation packages \cite{chow2026reliably}. These developments
raise a broader question: what scientific questions could we address
if we could design, validate, and optimize scientific software on
demand? With sufficiently low development and validation costs,
generality would no longer need to be a default design requirement
for every investigation. Numerical algorithms, software architectures
and hardware-specific implementations could be co-designed around
a particular scientific objective. The resulting freedom to combine
new functionality with greater computational efficiency could
fundamentally alter the range of scientific questions open to
investigation.

\begin{figure}[!htbp]
  \centering
  \captionsetup{font=footnotesize}
  \includegraphics[width=\textwidth,height=0.9\textheight,keepaspectratio]
    {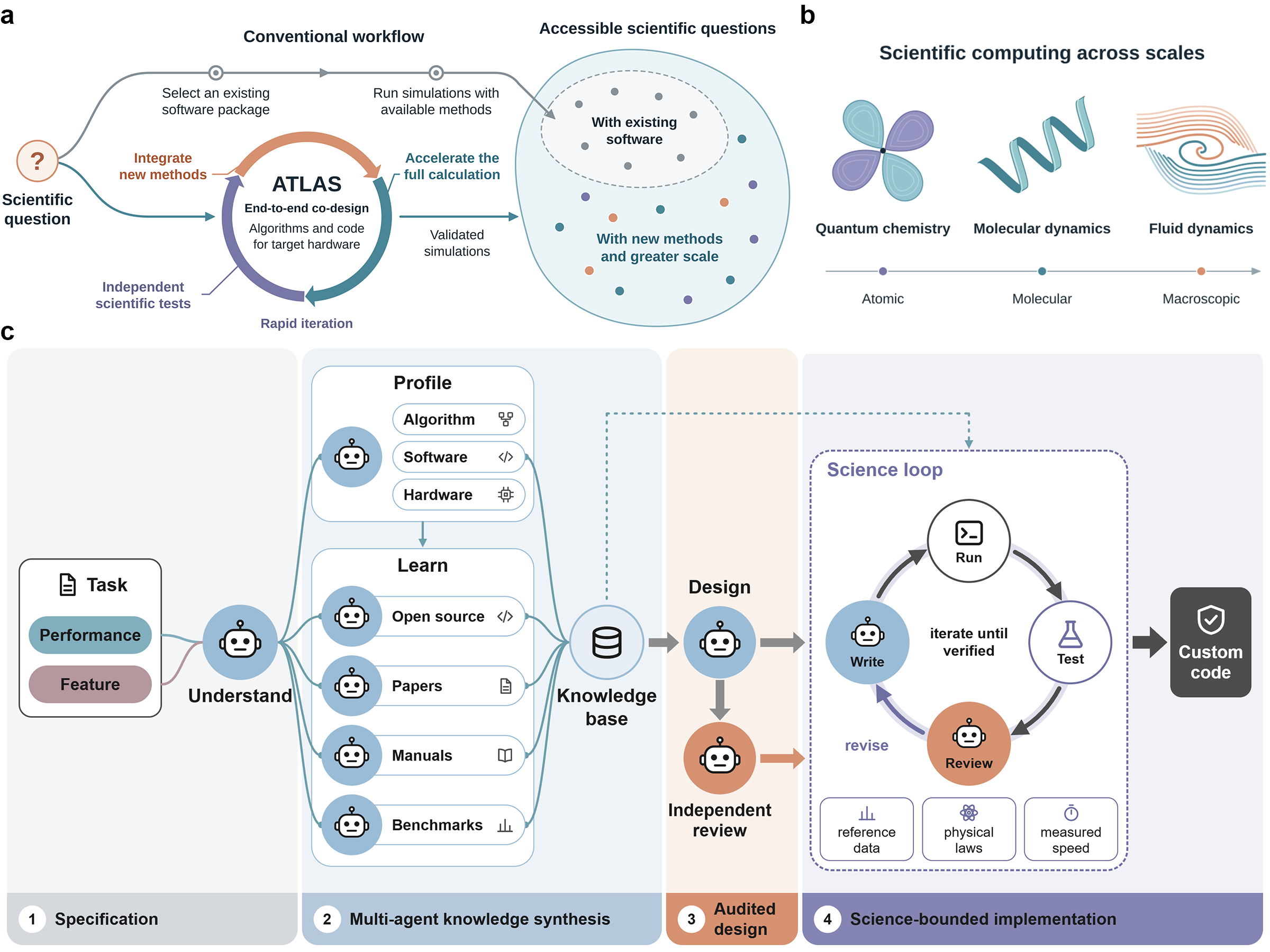}
  \caption{\noindent\textbf{ATLAS expands the scope of scientific
  inquiry through on-demand software design.}
  (\textbf{a}) The scientific questions accessible through numerical
  simulation depend on the methods available in existing software
  and the computational scales at which they can be applied.
  Starting from a scientific question, ATLAS co-designs numerical
  algorithms and software implementations for the target hardware,
  iteratively integrating new functionality, optimizing end-to-end
  performance, and testing scientific validity. The shaded region
  illustrates how advances in both functionality and performance
  can bring previously impractical investigations within reach.
  (\textbf{b}) Applications across disciplines and physical scales,
  from electronic structure calculations at the atomic scale to
  molecular dynamics and macroscopic fluid simulations.
  (\textbf{c}) The ATLAS multi-agent framework translates scientific
  objectives into functional requirements and performance targets.
  Specialized agents synthesize knowledge from existing software,
  scientific literature, and hardware characteristics to inform
  a task-specific design, which undergoes independent review.
  During implementation, agents iteratively write, execute, test,
  and revise the code. Independent comparisons with reference data
  and tests of physical constraints establish the scientific
  reliability of each implementation, while measured performance
  guides further optimization.}
  \label{fig:framework}
\end{figure}

Realizing this possibility requires establishing the scientific
reliability of software generated on demand. Established simulation
packages have accumulated decades of scrutiny through community use,
independent comparisons and validation against theory and experiment
\cite{lejaeghere2016reproducibility}. Newly generated implementations
lack this history, while the probabilistic nature of LLMs introduces
additional uncertainty into their development
\cite{ouyang2025empirical}. Even subtle implementation errors can
alter scientific predictions without causing apparent computational
failures \cite{merali2010error}. The challenge is therefore to
harness the generative capabilities of LLMs while establishing the
scientific validity of their implementations through independent,
reproducible numerical and physical tests
\cite{malica2026verification}.

Two features of language models complicate this assessment. Their
training corpora include the source histories of most established
scientific packages, so apparent success on a rewriting task may
reflect recall rather than design. And their outputs are not
deterministic, so a single successful run is weak evidence of a
reliable capability \cite{ouyang2025empirical}. Claims about
generated scientific software therefore require evidence about
both.

Here we introduce ATLAS, a multi-agent framework for the
on-demand design, validation and optimization of scientific
software. Across 51 tasks spanning three scientific disciplines,
ATLAS achieved the highest task coverage among the evaluated
workflows, with particularly pronounced gains in software
redesign. We demonstrate the scientific reach of ATLAS across electronic structure, biomolecular dynamics, and macroscopic fluid flows: solvent reorganization emerged as a key determinant of fluorescence quenching in molecular probes;
preferential reversal of carbon--carbon bond formation enhanced regioselectivity in a designed enzyme; and rotation intensified background vertical motion in stratified turbulence, masking the statistical signature of extreme vertical drafts. In each case the software was written for the question rather than
the question adapted to the software, and in each case the
resulting calculation had not previously been performed.

\section{Results}

\subsection{On-demand scientific software design with ATLAS}

\begin{figure}[!htbp]
  \centering
  \captionsetup{font=footnotesize}
  \includegraphics[width=\textwidth,height=0.9\textheight,keepaspectratio]
    {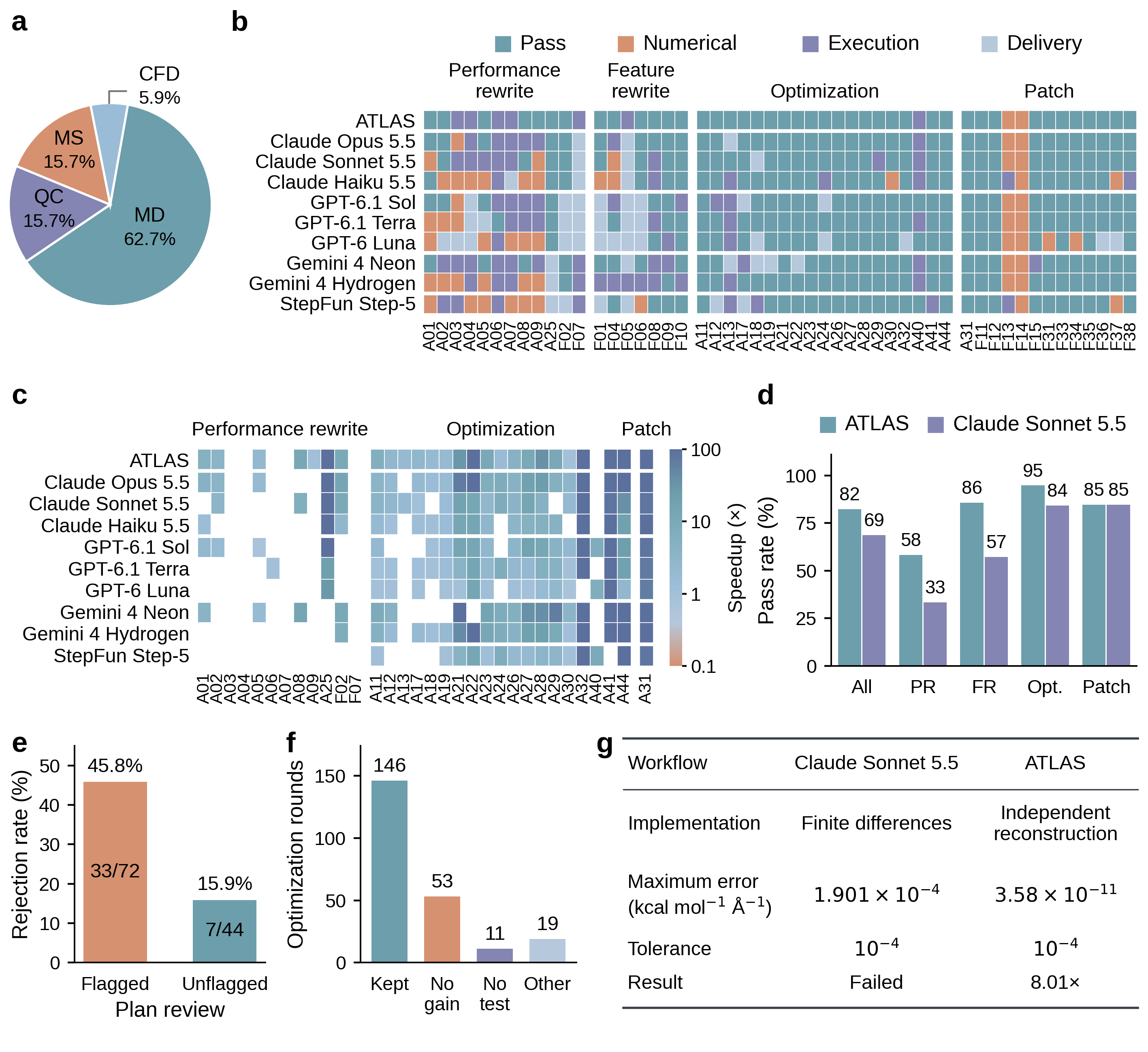}
  \caption{\noindent\textbf{Evaluation of ATLAS across scientific
  software development tasks.}
  (\textbf{a}) Distribution of 51 benchmark tasks across molecular
  dynamics (MD), quantum chemistry (QC), materials science (MS),
  and computational fluid dynamics (CFD).
  (\textbf{b}) Task-level outcomes for ATLAS and nine standalone
  coding agents. Colors indicate successful completion or the
  first reported failure in numerical accuracy, execution, or
  software delivery.
  (\textbf{c}) Computational speedup relative to the reference
  implementation across 32 performance tasks. White cells indicate
  unsuccessful completion. The color scale saturates at
  $100\times$.
  (\textbf{d}) Pass rates of ATLAS and standalone Claude Sonnet 5.5
  across all tasks and separately for performance rewrites (PR),
  feature rewrites (FR), optimizations (Opt.), and patches.
  Both workflows use the same underlying language model.
  (\textbf{e}) Rejection rates for implementations with
  and without blocking issues identified during independent
  design review. Fractions indicate rejected candidates among
  those receiving an external verdict.
  (\textbf{f}) Outcomes of 229 iterative optimization rounds.
  Retained changes satisfied numerical equivalence checks and
  reduced runtime. Rejected changes lacked a verified performance
  gain, an equivalence test, or failed other acceptance criteria.
  (\textbf{g}) Comparison of bias-force validation strategies
  for an enhanced sampling task (F04). Maximum absolute force
  errors were evaluated against an independent PLUMED reference.
  The ATLAS implementation satisfied the prescribed numerical
  tolerance and achieved an 8.01-fold speedup over the reference
  program.}
  \label{fig:benchmark}
\end{figure}

We developed ATLAS to investigate how the freedom to redesign
scientific software could expand the scope of scientific inquiry
(Fig.~1a). Across physical scales, advances in computational
methods and performance can enable qualitatively different
scientific investigations (Fig.~1b). ATLAS co-designs numerical
algorithms and software implementations around individual
scientific objectives, with physical and numerical constraints
guiding each stage of development (Fig.~1c). Generation and
verification are carried out by separate agents with separate
acceptance criteria, so that an implementation is retained only
when it reproduces reference data, satisfies prescribed physical
constraints and passes numerical equivalence tests. The separation
is organizational rather than epistemic: both stages draw on the
same reference software and literature.

We evaluated ATLAS and nine standalone coding agents on
51 tasks spanning multiple scientific disciplines (Fig.~2a) and diverse computing architectures. ATLAS is model-agnostic by design;
unless stated otherwise, benchmark results use Claude Sonnet 5.5
for every agent role, and the case studies below use the frontier
model available at the time of each investigation. ATLAS completed 82\% of tasks,
compared with 49--75\% for standalone agents
(Fig.~2b). With the same underlying model,
Claude Sonnet 5.5, task coverage increased from 35 to
42 of 51 tasks (paired McNemar test, $P=0.035$ after correction
for multiple comparisons).
Of the 32 tasks with performance targets, 25 were completed by
both workflows; ATLAS produced the faster implementation in 21 of
these, with a geometric mean speedup of 2.25-fold (Fig.~2c).
The largest gains occurred in software rewrites, with 13 of 19 tasks completed
by ATLAS compared with eight by standalone Sonnet
(Fig.~2d).

ATLAS reduced failures primarily in numerical accuracy and
compliance with software requirements.
Independent review identified potential problems before
implementation, with flagged designs nearly three times as
likely to fail subsequent evaluation (Fig.~2e). During
optimization, numerical equivalence tests and performance
measurements guided the selection of 146 of 229 proposed
changes (Fig.~2f). These mechanisms allow scientific evidence
to guide both software design and its iterative refinement.
In one molecular dynamics task (F04), standalone Sonnet
chose to verify bias forces by finite differentiation of
its own potential, whereas ATLAS, informed by existing
implementations and scientific literature, chose to reconstruct
the bias forces independently.
Only the ATLAS implementation satisfied the prescribed
numerical tolerance, achieving an eightfold speedup over
the reference program (Fig.~2g).

\subsection[Predicting solvent-dependent fluorescence quenching in molecular probes]{\raggedright Predicting solvent-dependent fluorescence quenching in molecular probes}

\begin{figure}[!htbp]
  \centering
  \captionsetup{font=footnotesize}
  \includegraphics[width=\textwidth,height=0.9\textheight,keepaspectratio]
    {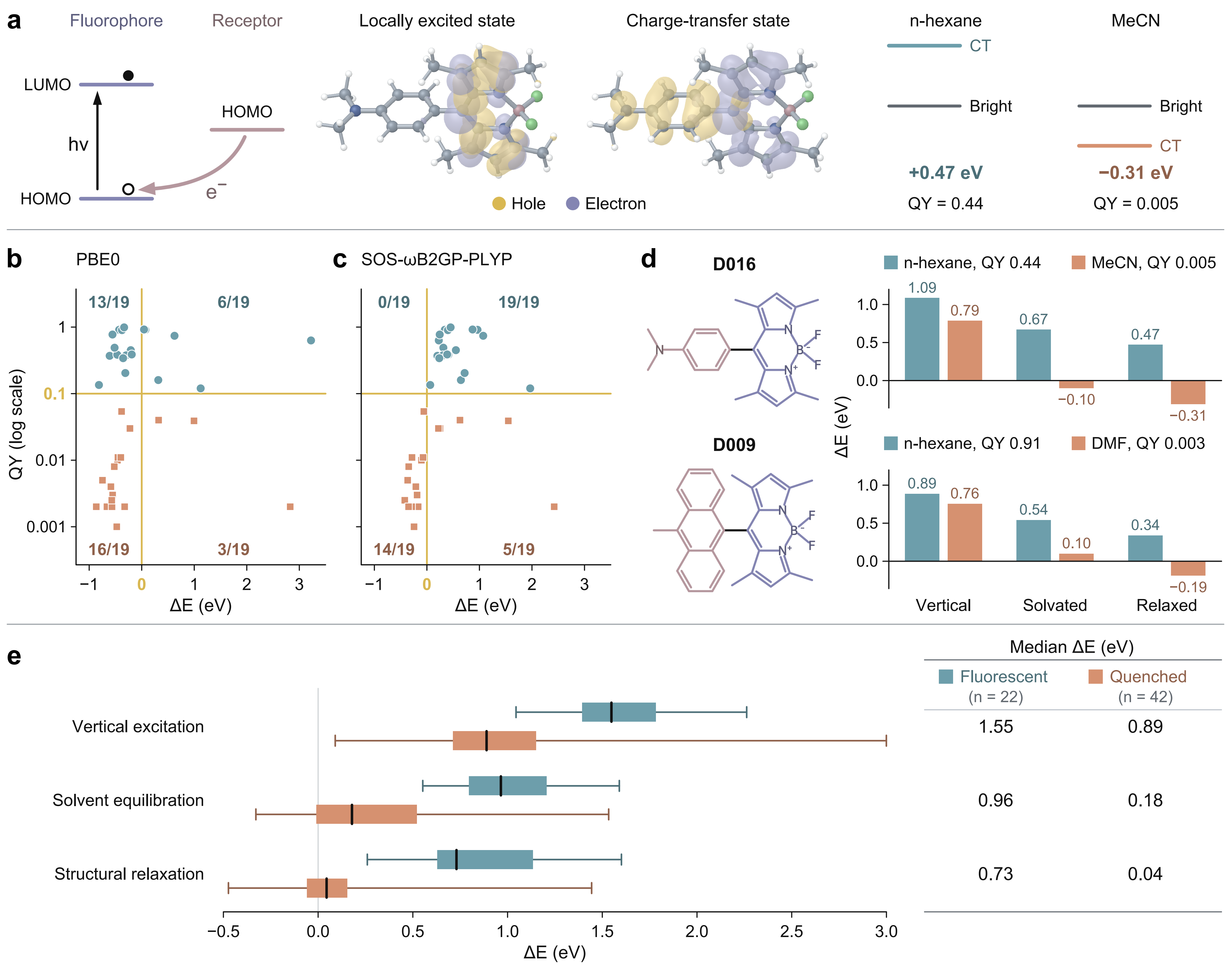}
  \caption{\noindent\textbf{Double-hybrid excited states predict
  solvent-dependent fluorescence quenching in PET probes.}
  (\textbf{a}) In photoinduced electron transfer (PET), an electron
  from the receptor fills the hole left on the excited fluorophore
  and the probe does not emit. Renderings show the hole (gold) and
  electron (violet) densities of the locally excited and
  charge-transfer (CT) states of D016 in acetonitrile (MeCN). Right,
  relaxed CT energies relative to the bright state in $n$-hexane,
  where D016 fluoresces, and in MeCN, where it is quenched. QY is the
  experimental fluorescence quantum yield.
  (\textbf{b},\textbf{c}) Experimental QY against the CT--bright gap
  $\Delta E$ for 86 dye--solvent pairs of 21 BODIPY
  dyes~\cite{joung2020experimental}, from vertical PBE0 excitations
  (\textbf{b}) and from SOS-$\omega$B2GP-PLYP with state-specific
  solvation on reoptimized structures (\textbf{c}). Gold lines mark
  QY $=0.1$ and $\Delta E=0$; quenching is predicted for
  $\Delta E<0$. Fractions count pairs in each quadrant among the
  fluorescent (circles) and quenched (squares) pairs.
  (\textbf{d}) $\Delta E$ of D016 and D009 at vertical excitation,
  after solvent equilibration and after structural relaxation.
  (\textbf{e}) $\Delta E$ of 64 PET probes~\cite{chi2020general} at
  the same three stages. Boxes span the interquartile range, black
  marks are medians and whiskers span the full range; the table
  gives group medians.}
  \label{fig:qm}
\end{figure}

Fluorescent probes for detecting ions and small molecules often
couple a receptor to a fluorophore~\cite{desilva2009fluorescent,chi2020general}. After
absorbing light, the fluorophore can emit a photon or accept an
electron from the receptor. The latter process, photoinduced
electron transfer (PET), populates a weakly emissive charge-transfer
(CT) state and quenches fluorescence. In a turn-on probe, binding
of the target suppresses PET and restores fluorescence. Solvent
polarity also affects this competition. The BODIPY dye D016, for
example, fluoresces in $n$-hexane but is quenched in acetonitrile
(Fig.~\ref{fig:qm}a). As polar solvent molecules reorient around
the separated charges, they preferentially stabilize the CT state.
Predicting quenching thus requires determining how solvent and
structural relaxation alter the energy gap between the CT state
and the bright state localized on the fluorophore.

Range-separated double hybrids can accurately describe both local
and intramolecular CT excitations~\cite{casanova2021timedependent,mester2022charge}.
However, no publicly available package provides analytic excited-state
gradients for TD-SOS-$\omega$B2GP-PLYP with state-specific solvation.
ATLAS, configured with ChatGPT~6 Astra, derived the analytic nuclear gradients of both the SOS-CIS(D)
correction and the state-specific solvation correction, then
implemented the full excited-state energy and gradient on GPUs. We benchmarked excitation energies against ORCA~\cite{neese2025orca}.
For the 23 members of the SBYD31 benchmark
set~\cite{sebastian2025sbyd31} for which reference values at this
level of theory are available, our excitation energies agreed with
the published results to within 5~meV.
For small molecules, the analytic gradients agreed with finite
differences to within $10^{-6}$~$E_{\mathrm h}$/bohr.
Excitation energy calculations on one GPU were 4--28 times faster
than the reference ORCA calculations on 32 CPU cores.

For 21 BODIPY dyes that fluoresce in one solvent and are quenched
in another~\cite{joung2020experimental}, we optimized both states
with a conventional hybrid functional and linear-response solvation,
then reoptimized them with the double hybrid and state-specific
solvation. The bright-state geometries changed little, as did most CT
geometries in nonpolar solvents. In polar solvents, however, the median twist angle
between the receptor and the fluorophore in the CT state increased from
$61^\circ$ to $90^\circ$. The median charge
transferred to the fluorophore rose from $0.69$ to $0.90\,e$,
and the median stabilization of the CT state was 0.35~eV. For D016 and D009, this relaxation turned
a near-zero gap after solvent equilibration into a clearly negative one
in the polar solvent, while the gap in $n$-hexane stayed positive
(Fig.~\ref{fig:qm}d).

To separate the two ingredients, we repeated the optimizations for
11 dye--solvent pairs with each changed alone. The
state-specific solvation gradient drove the reorganization: with the
hybrid functional and state-specific solvation, the CT state again
twisted to $90^\circ$ and recovered 86--92\% of the full
stabilization. With the double hybrid and linear-response solvation,
it reached $90^\circ$ only in DMF. In dichloromethane and acetonitrile
the twist stopped near $55^\circ$ with less than
$0.65\,e$ transferred, or the CT state was lost during the
optimization.

Using the same double-hybrid method to evaluate both sets of
geometries, we classified a dye--solvent pair as quenched whenever
the relaxed CT state lay below the bright state (Fig.~\ref{fig:qm}b,c). The criterion is empirical rather than a rate
model. Reoptimization increased the number of correct assignments
from 24 to 36 of the 41 dye--solvent pairs for which experimental
quantum yields are reported in both solvents. The improvement came
from quenched pairs, of which 15 of 20 were correctly
assigned after reoptimization compared with 3 of 20 before,
while all 21 fluorescent
pairs were assigned correctly in both cases.

In a separate set of 64 PET probes~\cite{chi2020general}, the bright state
lay below the CT state at the absorption geometry in every case
(Fig.~\ref{fig:qm}e). Solvent equilibration lowered the CT state
relative to the bright state by a median of 0.71~eV and
subsequent structural relaxation by a further 0.14~eV.
Without this relaxation, the sign of the gap would have classified
all 64 probes as fluorescent.

Two limitations bound this analysis. Both solvents were
represented by a continuum, whereas the mechanism we infer
involves reorientation of individual solvent molecules around the
separated charges. And the sign of the gap is a proxy for a
competition between rates: photoinduced electron transfer depends
on the driving force, the reorganization energy and the electronic
coupling, so a small negative gap with weak coupling need not
quench.

\subsection{Resolving enzyme selectivity through multiscale simulation and microkinetics}
Understanding how enzymes discriminate among competing reaction
pathways requires an accurate description of chemical transformations
and extensive sampling of the conformations in which they occur.
Hybrid quantum mechanics/molecular mechanics (QM/MM) methods
\cite{warshel1972calculation,warshel1976theoretical}
provide a reactive description of enzyme catalysis at a computational
cost that limits such sampling. Replacing the quantum mechanical description with machine-learning interatomic potentials in ML/MM simulations substantially reduces this cost
\cite{wang2025accurate,wang2026multiscale,wang2026highthroughput}.
However, resolving the kinetics of competing multistep reactions
requires efficient integration of reactive potentials with
extensive free-energy sampling.

We developed ClickMD with ATLAS using Claude Opus 5.5. The
resulting molecular dynamics engine reproduced reference energy
components and yielded thermodynamic and structural properties
comparable to those obtained with established simulation packages. Across ten solvated protein
systems, ClickMD achieved approximately three- to sevenfold higher
simulation throughput than \texttt{pmemd.cuda}
\cite{case2025recent} and GROMACS \cite{abraham2015gromacs}.
We subsequently integrated ML/MM with enhanced sampling in
ClickMD (Fig.~4a). For the largest ML region examined, ML/MM
simulations ran 290 times faster than the same calculation in
\texttt{sander}. Combined with the
advantage of ML/MM over QM/MM at this system size
\cite{wang2026highthroughput}, this corresponds to an estimated
five orders of magnitude in aggregate.
This increase in throughput enabled systematic free-energy calculations
across multiple competing reaction pathways.

\begin{figure}[!htbp]
  \centering
  \captionsetup{font=footnotesize}
  \includegraphics[width=0.88\textwidth,keepaspectratio]
    {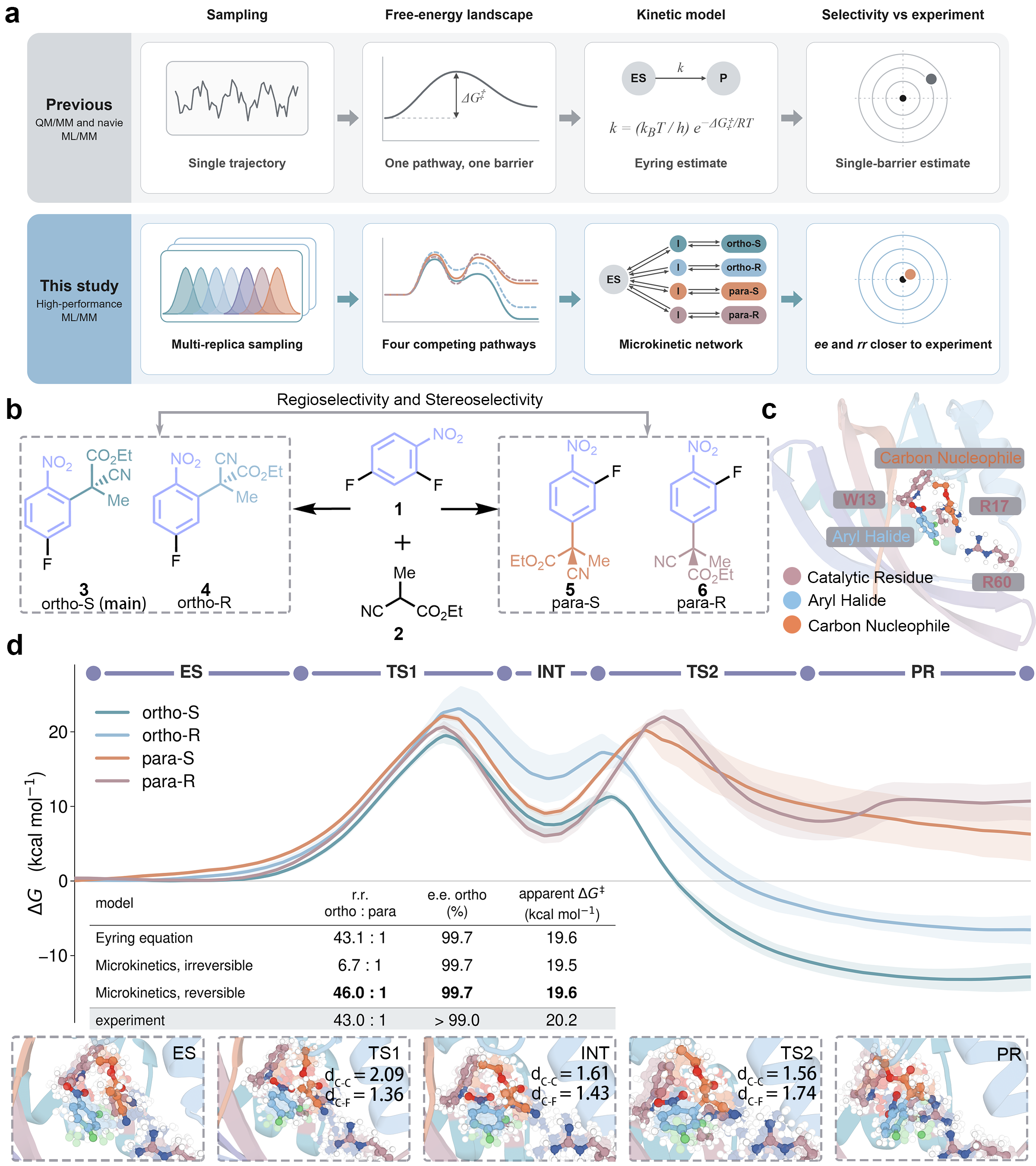}
  \caption{\noindent\textbf{Multiscale simulations resolve the
  kinetic origins of enzyme selectivity.}
  (\textbf{a}) High-performance machine learning/molecular mechanics
  (ML/MM) simulations enable extensive sampling of competing reaction
  pathways and the construction of microkinetic models that account
  for intermediate formation and reaction reversibility.
  (\textbf{b}) Nucleophilic aromatic substitution catalyzed by
  S$_{\mathrm{N}}$Ar2.4, an enzyme evolved from a \textit{de novo}
  designed protein \cite{roberts2026engineering}. Reaction of
  2,4-difluoronitrobenzene (\textbf{1}) with ethyl
  2-cyanopropanoate (\textbf{2}) gives four possible products
  (\textbf{3} to \textbf{6}), with the \textit{ortho}-S product
  (\textbf{3}) predominating.
  (\textbf{c}) Active-site configuration showing the aryl halide
  (blue), carbon nucleophile (orange), and catalytic residues
  Trp13, Arg17, and Arg60 (pink).
  (\textbf{d}) ML/MM free-energy profiles for the four competing
  pathways. Each pathway proceeds from the enzyme--substrate
  complex (ES) through nucleophilic addition (TS1), a tetrahedral
  Meisenheimer intermediate (INT), and fluoride elimination (TS2)
  to the product state (PR). The inset compares predicted
  regioisomeric ratios (r.r.), enantiomeric excesses (e.e.) of
  the \textit{ortho} product, and apparent activation free energies
  ($\Delta G^{\ddagger}$) with experimental measurements.
 Representative configurations
  along the dominant \textit{ortho}-S pathway are shown below,
  with C--C and C--F distances in \AA.}
  \label{fig:enzyme}
\end{figure}

We applied this capability to S$_{\mathrm{N}}$Ar2.4, an enzyme
evolved from a \textit{de novo} designed protein that catalyzes
regio- and enantioselective nucleophilic aromatic substitution
\cite{roberts2026engineering}. Previous simulations implicated
substrate preorganization in regioselectivity but left the
relative energetics of the competing pathways unresolved
\cite{roberts2026engineering}. We therefore computed free-energy
profiles for all four combinations of attack position and
enolate face (Fig.~4b--d).
Whereas previous QM/MM calculations supported a concerted
mechanism in a related enzyme \cite{lister2026directed},
all four pathways in S$_{\mathrm{N}}$Ar2.4 exhibited a
free-energy minimum corresponding to a tetrahedral
Meisenheimer intermediate. Consistent with the
proposed roles of Arg17 and Trp13 \cite{roberts2026engineering},
distinct substrate orientations altered their interactions
with the reacting groups. In particular, Arg17 was positioned
closer to the departing fluoride in the \textit{ortho} pathways, which exhibited substantially
lower elimination barriers (Fig.~4d).

To determine how these intermediates influence product
selectivity, we extended our previous microkinetic model
\cite{wang2026highthroughput} to four competing pathways with
reversible nucleophilic addition. The \textit{para}-R addition
barrier lay only 1.2~kcal~mol$^{-1}$ above that of the dominant
\textit{ortho}-S pathway, a difference that an irreversible
treatment converts directly into a 6.7:1 regioisomeric ratio, far
below the 43:1 observed experimentally
\cite{roberts2026engineering}. Because the \textit{para}-R
intermediate reverts to reactants more readily than it eliminates
fluoride, the model predicts that 93\% of such intermediates
return to reactants. Accounting for this reversibility raised the
predicted \textit{ortho}:\textit{para} ratio to 46:1 and
reproduced the high enantiomeric excess of the \textit{ortho}
product (99.7\% versus $>$99\% \cite{roberts2026engineering},
Fig.~4d). Given the sensitivity of a ratio to small errors in
relative barriers, the agreement is not quantitative; the result we
draw is the qualitative one, that regioselectivity in this enzyme
is set at the elimination step rather than at addition.

A simpler treatment, taking the higher of the two transition
states in each channel as a single effective barrier, gave 43.1:1.
The two models coincide when the elimination barrier exceeds the
reverse-addition barrier by enough that the flux-partitioning
factor $k_2/(k_{-1}+k_2)$ approaches unity or zero, so that the
slowest step alone determines the outcome;
S$_{\mathrm{N}}$Ar2.4, a highly evolved enzyme, satisfies this
condition in all four channels. The treatments diverge where the
barriers are comparable, which is the regime of newly designed
enzymes with weaker selectivity, and it is there that resolving
individual reaction fluxes should matter most.

\subsection{Rotation masks extreme vertical drafts in stratified turbulence}

Stable density stratification inhibits vertical motion in the
atmosphere and ocean, yet stratified turbulence can produce rare,
intense vertical drafts \cite{dasaro2007,chau2021}. As first
characterized in direct numerical simulations
\cite{feraco2018,pouquet2019,marino2022,song2026,reartes2026},
these events are particularly prominent over a narrow range of
stratification, where the kurtosis of vertical velocity, $K_w$,
which measures how strongly extreme values stand out from the
rest, peaks sharply. Geophysical flows also rotate, yet previous studies
of forced turbulence have examined $K_w$ only in the absence of
rotation \cite{feraco2018} or at a single ratio of rotation to
stratification \cite{buaria2020,pouquet2023}, so how rotation
changes this peak remains unmapped. Because rare events contribute
disproportionately to $K_w$, mapping this dependence is best done
with long, repeated simulations across both parameters, which
would take weeks on eight GPUs with existing code.

To make such a survey feasible, we used ATLAS configured with Gemini 4 Carbon to redesign the
GPU implementation of the rotating, stratified Boussinesq
equations while retaining the numerical scheme of GHOST
\cite{mininni2011,rosenberg2020}. On the same GPU, the resulting
solver ran 8--10 times faster and required approximately half
the memory (Fig.~5a).
Starting from identical initial conditions, the two
implementations agreed to round-off precision until their chaotic
trajectories separated, at a rate indistinguishable from that
between two GHOST simulations differing by a round-off-level
perturbation.
Further validation included comparisons with an analytical wave solution,
the energy spectrum of isotropic turbulence and published simulations
\cite{feraco2018,feraco2021,buaria2020}.

\begin{figure}[!htbp]
  \centering
  \captionsetup{font=footnotesize}
  \includegraphics[width=0.72\textwidth]{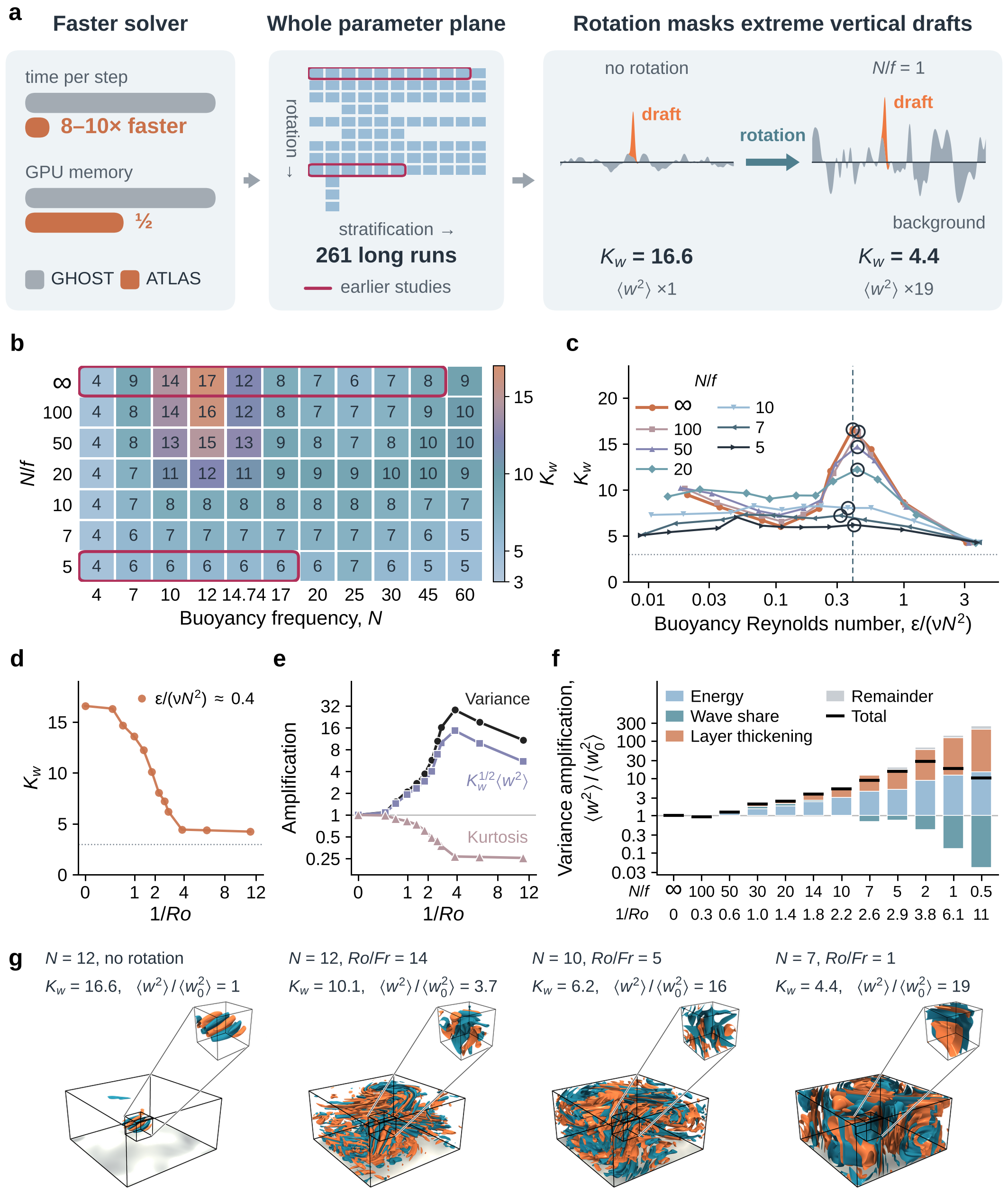}
  \caption{\noindent\textbf{Rotation reduces the statistical
  prominence of extreme vertical drafts in stratified turbulence.}
  (\textbf{a}) Computational performance of the ATLAS-generated
  GPU solver relative to GHOST and the resulting gains in
  simulation duration, spatial resolution and parameter-space
  coverage.
  (\textbf{b}) Vertical velocity kurtosis, $K_w$, across buoyancy
  frequencies $N$ and ratios of buoyancy to Coriolis frequency,
  $N/f=\mathrm{Ro}/\mathrm{Fr}$, where $\mathrm{Ro}$ and
  $\mathrm{Fr}$ denote the Rossby and Froude numbers, respectively.
  Colors and numbers indicate the time-averaged
  $\langle w^4\rangle/\langle w^2\rangle^2$ averaged over three
  realizations, where $w$ is the vertical velocity and brackets
  denote spatial averages. The nonrotating limit is denoted by
  $\infty$. Red outlines indicate the overlapping parameter
  ranges of previous forced simulations
  \cite{feraco2018,buaria2020}. Partially sampled rows at
  $N/f=30$ and 14 are omitted.
  (\textbf{c}) $K_w$ as a function of the buoyancy Reynolds
  number, $\varepsilon/(\nu N^2)$, where $\varepsilon$ is the
  energy dissipation rate and $\nu$ is the kinematic viscosity.
  The dashed line marks the nonrotating peak at 0.40.
  Open circles identify the nearest sampled condition for each
  $N/f$.
  (\textbf{d}) Dependence of $K_w$ on inverse Rossby number
  at these conditions.
  (\textbf{e}) Vertical velocity variance,
  $K_w^{1/2}\langle w^2\rangle$, and $K_w$, normalized to
  their nonrotating values. The horizontal axes in
  (\textbf{d}) and (\textbf{e}) use a square-root scale.
  (\textbf{f}) Decomposition of the variance amplification into
  contributions from energy outside the mean shear flow, wave
  energy fraction,
  layer thickening and a residual term, obtained from simulations
  at twice the spatial resolution. Black ticks denote the total
  amplification.
  (\textbf{g}) Isosurfaces of upward (orange) and downward
  (teal) velocity at a common magnitude for four rotation rates.
  Snapshots were selected at instantaneous kurtoses closest to
  their respective time averages. Insets magnify the region of
  maximum absolute vertical velocity. Dotted lines indicate the
  Gaussian kurtosis of 3. Gray horizontal lines indicate unit
  amplification.}
  \label{fig:cfd}
\end{figure}

Across 261 simulations, each repeated in three independent
realizations, we mapped the dependence of $K_w$ on stratification
and rotation (Fig.~5b).
As shown for stratified turbulence in earlier work
\cite{song2026}, the buoyancy Reynolds number,
$\varepsilon/(\nu N^2)$, where $\varepsilon$ is the dissipation
rate, $\nu$ the viscosity and $N$ the buoyancy frequency, locates
the kurtosis peak more precisely than the Froude number, which is
small when stratification is strong (Fig.~5c). Near this peak,
at $\varepsilon/(\nu N^2)\approx 0.4$, $K_w$ decreased with
increasing rotation before approaching a plateau
(Fig.~5d). At a ratio of buoyancy to Coriolis
frequency of $N/f=1$, $K_w$ fell from 16.6 to 4.4 relative
to the nonrotating case, even as the vertical velocity variance
increased 19-fold (Fig.~5e,g). The rotating value remains above
the Gaussian value of 3, so extreme drafts persist; what changes
is their prominence against the background.

The decline in kurtosis reflects a disproportionate increase
in background vertical motion \cite{pouquet2018}. An energy
decomposition attributed the initial increase in vertical
velocity variance mainly to greater energy outside the mean
shear flow. As rotation strengthened, the thickening of
stratified layers sustained the elevated variance
\cite{waite2006}, despite a shift in energy from waves to
vortices \cite{waite2006,herbert2016}
(Fig.~5f). Correspondingly, vertically flattened
flow structures became increasingly elongated in the vertical
direction (Fig.~5g). A decrease in kurtosis therefore does not
imply a reduction in extreme vertical drafts, and may accompany an
increase in their absolute magnitude. Because $K_w$ has been used
as the principal diagnostic for extreme vertical motion in
stratified turbulence
\cite{feraco2018,pouquet2019,marino2022,song2026,reartes2026},
this reverses its interpretation once rotation is present: in
rotating flows the fourth moment must be read together with the
variance.

\section{Discussion}
A computational scientist chooses among the methods implemented in
the available software, at the scales that software can reach.
General-purpose packages are general because they must be. Each
represents years of development and an extended period of
community validation \cite{lejaeghere2016reproducibility}. The
consequence is that investigations are shaped by the software that
exists. The three studies reported here reverse that order. In
each, the software was written for the question. The result was
not a faster version of a calculation already being performed, but
a calculation that was not being performed.

In each case a specific limitation separated an established theory
from an unanswered question. No package provided analytic
excited-state gradients for the functional and solvation model the
photophysics required. No engine delivered the ML/MM throughput
needed to resolve four competing enzymatic pathways. No GPU solver
was fast or compact enough for a survey of several hundred runs of
a fourth-order statistic. None of these limitations was
fundamental. None would have justified the development effort that
removing it conventionally requires. All three investigations would
therefore have been abandoned at the planning stage.

What made them tractable was that functionality and performance
were addressed together rather than traded against each other.
Neither alone would have sufficed. Analytic gradients for a double
hybrid with state-specific solvation are of limited use at the cost
of a conventional implementation, because the 21 dyes required
repeated geometry optimizations on two electronic states. The
implementation was useful because it was also 4--28 times faster
than the reference. ML/MM accuracy is of limited use if one
free-energy profile exhausts the available computing. Four profiles
with converged sampling were needed before the kinetic question
could be posed. The turbulence solver changed no numerics, and the
261 runs it permitted are what turned a single comparison into a
map. Functionality determines which questions can be posed.
Performance determines which can be answered. When software is
designed for one question, both can be addressed in the same step.

Designing software for a single investigation also removes
generality as a design requirement. Established packages must serve
many users, which constrains their performance and delays their
features. That is the appropriate trade for software on which
decades of work depend. A program written for one investigation
can be narrow, and a narrow program can be both faster and more
specific. The practical consequence is a change in the order of
reasoning, from asking which package can perform a calculation to
asking which calculation would settle a question. The scope of the
approach is correspondingly bounded. It applies where the
underlying theory is established and where reference data or
physical constraints exist against which an implementation can be
checked. It does not apply where the method itself is in question.

Verification is the binding constraint. The cost of producing a
plausible implementation has fallen by orders of magnitude. The
cost of establishing that an implementation is scientifically
correct has not. Our verification rests on three kinds of evidence,
and their availability differs. Comparison against an established
reference implementation is the strongest, but exists only where
the problem has already been solved. Physical and numerical
invariants are available far more widely, and include conservation,
symmetry, limiting behaviour and the agreement of analytic
gradients with finite differences. They constrain error classes
unevenly. Agreement with experiment is the most convincing and the
least available, since it presumes the measurement exists. The
limiting case is software written to compute a quantity that has
not been computed before, where no reference exists by
construction. The excited-state gradient implementation is such a
case, and the checks applied to it generalize. Comparing analytic
gradients with finite differences of the implementation's own
energy tests internal consistency, not correctness. Comparison of
the energy itself against an independent implementation tests
correctness. Physical constraints supply the remaining checks:
translational and rotational invariance of the total force,
reduction of state-specific solvation to the linear-response result
at vanishing polarity, size-consistency, and the expected
basis-set-limit behaviour. The last check is agreement with an
experimental observable that the gradient controls. Protocols of
this kind, rather than any
particular model or framework, are what make generated scientific
software usable.

Several limitations bound our conclusions. The benchmark tasks were
selected by the authors of the framework, and although they span
four disciplines and a wide range of software sizes, selection bias
is not excluded. Most reference implementations are public and
predate the training cutoffs of the models we evaluated, so recall
cannot be fully separated from design. Verification is itself
mediated by language models that draw on the same reference
software and literature as generation, so correlated failure modes
cannot be excluded. The generated codes are specialized programs
validated for the regimes in which we used them. They are not
drop-in replacements for the packages they were compared against,
and their behaviour outside those regimes is untested.

\section{Conclusion}
ATLAS co-designs numerical algorithms and their software
implementations around individual scientific objectives. Each
implementation is checked against reference data and prescribed
physical constraints before it is used. The framework completed
82\% of 51 benchmark tasks, against 49--75\% for standalone coding
agents, with the largest gains in software rewrites. Applied to
three fields, it produced implementations that no existing package
provides. These resolved the role of solvent reorganization in
fluorescence quenching, the kinetic origin of regioselectivity in
a designed enzyme, and the effect of rotation on extreme vertical
drafts in stratified turbulence. None of these results required
new theory. Each required functionality and performance that a
general-purpose package cannot provide together, and that no
community would develop for a single study.

How far the approach extends depends on verification. Generating a
plausible implementation is now inexpensive; establishing that it
is correct is not. The calculations of greatest interest are those
for which no reference implementation exists, so verification must
rest on physical and numerical constraints alone. Developing such
checks, and reporting them with the code they validate, is the
substantive requirement that remains. Where they are available,
co-design applies to any problem in which an established theory is
separated from an unanswered question by software that has not
been written. Coupled multiphysics simulation is one such problem.
Closed-loop experimental platforms are another, since there the
software must be revised as often as the measurement. As the cost
of writing specialized software falls, the methods already
implemented need not determine which questions are asked.

\section{Use of Large Language Models}
Large language models were central to this work as research tools:
ATLAS employs them to design, implement, verify and optimize the
software described here. All generated code
was verified as described, and all scientific conclusions were
reviewed and validated by the authors, who take full
responsibility for them.

\section{Methods}

\subsection{Electrostatic embedding in ML/MM simulations}

The machine learning (ML) region comprises the substrates and selected
side chains. The remaining atoms form the molecular mechanics (MM)
region. Following Wang et al.~\cite{wang2026multiscale}, hydrogen link atoms
cap cleaved C$\alpha$--C$\beta$ bonds 1.09~\AA{} from the ML atom.
Boundary MM charges are redistributed among bonded neighbors.

The total potential energy and the nonbonded coupling between regions
follow the partitioning of the earlier ML/MM model~\cite{wang2026highthroughput}.
\begin{align}
 E_{\mathrm{tot}} &=
 E_{\mathrm{MM}}+E_{\mathrm{ML}}+E_{\mathrm{ML\text{--}MM}},\\
 E_{\mathrm{ML\text{--}MM}} &=
 E_{\mathrm{ML\text{--}MM}}^{\mathrm{vdW}}+
 E_{\mathrm{ML\text{--}MM}}^{\mathrm{elec}}.
\end{align}
Here $E_{\mathrm{MM}}$ includes interactions within the MM region,
bonded terms spanning the boundary and the retained periodic-image
contributions evaluated with force-field charges by particle mesh Ewald.
$E_{\mathrm{ML}}$ is the energy of the capped ML region in the absence
of the MM field. The force field describes $E_{\mathrm{ML\text{--}MM}}^{\mathrm{vdW}}$
through Lennard-Jones interactions.

The embedded energy of the ML region includes the direct electrostatic
coupling to the MM environment.
\begin{equation}
 E_{\mathrm{ML}}^{\mathrm{emb}}(\mathbf R_{\mathrm{ML}};\{V_i,\mathbf E_i\})
 = E_{\mathrm{ML}}+E_{\mathrm{ML\text{--}MM}}^{\mathrm{elec}}.
\end{equation}
This energy enters $E_{\mathrm{tot}}$ without a separate direct
ML--MM Coulomb sum. At each time step, the MM charges generate a
potential $V_i$ and a field $\mathbf E_i$ at each ML site $i$,
including hydrogen link atoms. The Gaussian-smoothed Coulomb kernel
used in the Gaussian expansion of the electrostatic potential
(GEEP)~\cite{Laino2005GEEP} attenuates the field at short range while
preserving the Coulomb limit at long range. The total potential and
field are
\begin{equation}
 V_i=k_e\sum_x w_{ix}q_x
 \frac{\operatorname{erf}[r_{ix}/(\sqrt{2}\sigma)]}{r_{ix}},
 \qquad \mathbf E_i=-\nabla_i V_i .
\end{equation}
Here $k_e$ is the Coulomb constant, $\sigma=2.0$~\AA{} and $r_{ix}$ is
the minimum-image distance to MM charge $q_x$. The sum includes all MM
sites in the cell without a radial cutoff. The weights $w_{ix}$ are zero
for excluded pairs, $1/\mathrm{SCEE}$ for 1--4 pairs and unity otherwise.

The potential and field enter the energy through the atomic response
properties of pretrained AIMNet2-Pol~\cite{aimnet2pol}. The network
inputs and weights are unchanged. The monopole energy is
$\sum_i\tilde q_i^0 V_i$, where a uniform shift of the predicted charges
enforces the formal charge of the ML region. Atomic dipoles respond to
the sum of the internal and external fields. For each substrate or side
chain $f$, the mean external field $\bar{\mathbf E}_f$ determines the
charge shifts $\Delta q_i=\Delta\mathbf P_i\cdot\bar{\mathbf E}_f$,
with $\sum_{i\in f}\Delta q_i=0$. The corresponding energy is
\begin{equation}
 E_{\mathrm{CT}}=\sum_f\left[
 \sum_{i\in f} V_i\Delta q_i
 +\tfrac{1}{2}\bar{\mathbf E}_f^{\mathsf T}\mathbf A_f\bar{\mathbf E}_f
 \right],
\end{equation}
where $\Delta\mathbf P_i$ is the atomic charge-response vector and
$\mathbf A_f$ is the symmetrized charge-transfer polarizability.

The field-dependent ML energy determines the forces on both regions~\cite{wang2026highthroughput}.
For an atom $a$ in either region, the chain rule gives
\begin{equation}
 \mathbf F_a=\mathbf F_a^{(0)}-\sum_i\left[
 \frac{\partial E_{\mathrm{ML}}^{\mathrm{emb}}}{\partial V_i}\nabla_a V_i+
 \sum_{\alpha=x,y,z}
 \frac{\partial E_{\mathrm{ML}}^{\mathrm{emb}}}{\partial E_{i\alpha}}\nabla_a E_{i\alpha}
 \right].
\end{equation}
Here $\mathbf F_a^{(0)}$ is the force obtained by differentiating $E_{\mathrm{tot}}$
at fixed $V_i$ and $\mathbf E_i$. The remaining terms account for changes
in the potential and field as ML sites or MM charges move. They transmit
the ML response to the MM atoms without changing the MM charges.
ClickMD evaluates these derivatives on a single GPU without
self-consistent iteration.

\subsection{Microkinetic prediction of regioselectivity and enantioselectivity}

The microkinetic model of Wang et al.~\cite{wang2026highthroughput} relates
product selectivity to competing fluxes from a common thioester
intermediate through two irreversible branches. The present model
extends this treatment to four competing pathways with reversible
addition. Attack at the \textit{ortho} or \textit{para} position from
either face of the enolate defines four channels, indexed by
$i=(r,s)$ with $r\in\{\textit{ortho},\textit{para}\}$ and $s\in\{S,R\}$.
Each channel connects the same enzyme--substrate complex (ES) to a
distinct Meisenheimer intermediate,
\begin{equation}
 \mathrm{ES}\underset{k_{-1,i}}{\overset{k_{1,i}}{\rightleftharpoons}}
 \mathrm{I}_i \overset{k_{2,i}}{\longrightarrow} \mathrm{P}_i .
\end{equation}
Reversal of addition regenerates ES, allowing entry into any of the
four channels. Fluoride elimination commits the intermediate to product.

Elementary rate constants follow the Eyring equation~\cite{eyring1935activated} at 303.15~K with
unit transmission coefficient. The ML/MM barriers for forward addition,
reverse addition and elimination are $G_{\mathrm{TS1},i}-G_{\mathrm{ES}}$,
$G_{\mathrm{TS1},i}-G_{\mathrm{I},i}$ and
$G_{\mathrm{TS2},i}-G_{\mathrm{I},i}$, respectively. At steady state
for each intermediate, the product flux is
\begin{equation}
 J_i=[\mathrm{ES}]\,k_{1,i}
 \frac{k_{2,i}}{k_{-1,i}+k_{2,i}}
 \equiv [\mathrm{ES}]\,k_{\mathrm{eff},i}.
\end{equation}
The fraction multiplying $k_{1,i}$ is the probability that the
intermediate eliminates fluoride before reverting to ES.

The normalized flux $p_i=J_i/\sum_j J_j$ gives the product fraction.
Summing over enantiomers gives the regioisomer ratio, and the flux
imbalance within each regioisomer gives the signed enantiomeric excess,
\begin{equation}
 \mathrm{r.r.}=\frac{p_{\mathrm{ortho},S}+p_{\mathrm{ortho},R}}
 {p_{\mathrm{para},S}+p_{\mathrm{para},R}},
 \qquad
 \mathrm{e.e.}_r=\frac{p_{r,S}-p_{r,R}}{p_{r,S}+p_{r,R}} .
\end{equation}

For comparison, the irreversible model sets $k_{-1,i}=0$. A second
approximation uses the higher of the two transition-state free energies
relative to ES as the sole barrier for each channel. In each treatment, inversion of the Eyring equation
for the sum of the channel rate constants gave the apparent activation
free energy.

\begin{acknowledgement}
This work was supported by funds from the National Institutes of Health (R35GM163906 and R01GM149705 to J.W.). X.G. thanks R. Marino and P. D. Mininni for providing simulation parameters and for comments on the fluid-dynamics section. L.F. acknowledges support from the National Science Foundation under Grant No. CBET-2552483. This research was supported in part by the University of Pittsburgh Center for Research Computing and Data, RRID:SCR 022735, through the resources provided. Specifically, this work used the H2P cluster, which is supported by NSF award number OAC-2117681. O.I. is supported by the National Science Foundation (NSF) through the Center for Computer-Assisted Synthesis (C-CAS) CHE-2202693 award. OI also acknowledges 3DS Science Ambassador Program. This work used Expanse (SDSC) and Delta (NCSA) systems through allocation from the Advanced Cyberinfrastructure Coordination Ecosystem: Services \& Support (ACCESS) program, which is supported by NSF grants \#2138259, \#2138286, \#2138307, \#2137603, and \#2138296. X.W. thanks Google for providing access to Google Antigravity through the Google Antigravity program for 10,000 scientists.

\end{acknowledgement}

\section{Author Contributions}

X.W., Y.W., Z.W., and X.G. contributed equally to this work. X.W., J.W., and O.I. conceived the study. X.W. designed the ATLAS framework and led its development and implementation. X.W., Y.W., Z.W., and X.G. developed the computational methodologies, implemented the software, performed the computational studies, and analyzed and visualized the results. I.C. and R.G. contributed to software development, data curation, and validation. T.N. contributed to data analysis and validation. L.F., Y.S., O.I., and J.W. provided resources and supervised the research. X.W. and J.W. coordinated the project. X.W. wrote the original manuscript. Y.W., Z.W., X.G., L.F., Y.S., O.I., and J.W. contributed to manuscript review and revision. All authors discussed the results and approved the final manuscript.

\section{Competing Interests}
The authors declare no competing interests. No author has a
financial relationship with the providers of the language models
used in this work.

\providecommand{\latin}[1]{#1}
\makeatletter
\providecommand{\doi}
  {\begingroup\let\do\@makeother\dospecials
  \catcode`\{=1 \catcode`\}=2 \doi@aux}
\providecommand{\doi@aux}[1]{\endgroup\texttt{#1}}
\makeatother
\providecommand*\mcitethebibliography{\thebibliography}
\csname @ifundefined\endcsname{endmcitethebibliography}
  {\let\endmcitethebibliography\endthebibliography}{}

\end{document}